\documentclass[11pt]{article}
\usepackage[a4paper,margin=25mm,top=22mm,bottom=21mm]{geometry}
\usepackage{amsmath,amssymb,booktabs,array,graphicx,xcolor}
\definecolor{sea}{RGB}{0,89,90}
\definecolor{deep}{RGB}{22,48,70}
\usepackage[colorlinks=true,citecolor=sea,urlcolor=sea,linkcolor=sea]{hyperref}
\title{\vspace{-1.4cm}\textcolor{deep}{\textbf{Gongwen's Last Exam: When Should a Chinese Administrative Draft Change?}}}
\author{Guangzhe Zhang\\[2pt]\small Independent Researcher}
\hypersetup{pdfauthor={Guangzhe Zhang},pdftitle={Gongwen's Last Exam: When Should a Chinese Administrative Draft Change?},pdfsubject={A controlled evaluation of Chinese administrative drafting}}
\date{}
\begin{document}
\maketitle
\vspace{-2em}
\begin{abstract}
Should a library change its decision on tactile labels when a reader makes the same error before instruction instead of after? What if only staff preference changes? Gongwen's Last Exam tests how writers and reviewers use evidence in Chinese administrative documents. Its two collections contain 72 fictional cases and 288 prompts across six genres. In a 30-case crossed audit, we reuse intact drafts under opposite decisions. By symmetry, any fixed document-only preference scores 50\%. Character bigram overlap scores 55.8\% from one file and 83.3\% when also given the matched opposite file. This advantage depends on how competing drafts are obtained. In an exploratory comparison, nine retained configurations from eight models each answered the same 120 revised prompts. We excluded one other configuration after scoring. Two model reviewers independently assessed each submission and jointly accepted 888 of 1,080. Only 159 of 270 configuration--case combinations passed all four variants. GPT-6.2 Sol led with 119 passes, followed by Gemini 4 Neon with 117 and Kimi K3.1 Pro with 111. Across the nine configurations, 503 same-prompt draft pairs had one confirmed pass and one failure. Single-file overlap favored the accepted draft in 76.3\% of comparisons. Omitting one configuration at a time changed which prompts qualified and yielded rates from 71.7\% to 81.1\%. Lexical performance thus depends on both the materials available to the scorer and the writers included in the comparison. No human reviewers validated the judgments.

\end{abstract}
\section{Introduction}
A library is testing tactile labels on book returns. If even one reader chooses the wrong slot and immediately repeats the mistake before receiving instructions, the library must replace the dots on all double-slot cabinets with raised strips. In the original file, one reader repeatedly chooses the wrong slot, but only after instruction, so the library should retain the dots. Moving that error to the initial unaided test would require strips, while changing staff preference alone never changes the decision. A reviewer judging the same notice to retain the dots should reverse the verdict only when the timing of the error changes.

We study this distinction in Chinese administrative drafting, or \emph{gongwen}. The task is to draft a title and body for a named recipient from a self-contained file. A good text must select evidence, connect conditions to their consequences, and convey the sender's authority in clear language. Two formulations may be equally useful even when their paragraph order differs. Two fluent, internally coherent documents may direct incompatible actions.

We ask three questions. Can a grader prefer the applicable document without exploiting artifacts of how incorrect answers were written? How much can lexical matching achieve when it is allowed to see a counterfactual source file? Do generated documents preserve the intended decision across all four evidence conditions, and how consistently do reviewers assess their usefulness?

We introduce a crossed test pairing a decision-relevant fact with a declared irrelevant detail. Each \emph{intact} document is reused in both its applicable and inapplicable settings. Under this balanced comparison, any fixed document-only preference scores exactly at chance. We also test lexical matching, blind single-document review and independently generated drafts. We report the earlier genre-pair study separately from the new study. Neither the title nor a high score establishes expert-level difficulty. The title refers to a final check before acting on a draft. Would this reader do the right thing if just one fact changed?

\section{Related work and scope}
Chinese administrative writing appears in a municipal funding request in Ziya \cite{ziya}, the generation of notices and minutes in MSGABench \cite{msga}, and exemplar-guided drafting in WPS Office Bench \cite{wps}. WritingBench derives criteria for individual prompts \cite{writing}, and HoWToBench organizes writing features hierarchically \cite{tow}. We ask a narrower question. When two otherwise similar files call for different decisions, can a writer or reviewer distinguish the evidence that matters from the detail that can safely change?

Our six genres draw on the definitions in Article~8 of China's regulations on official documents. Article~15(4) bars embedding requests for approval in reports to a superior \cite{reg}. Guidance on limiting unnecessary reporting requirements motivates a separate check for invented duties \cite{burden}. We use analogous forms in fictional public institutions and assess neither legal validity nor formal issuance. Typography, retrieval and open-ended policy design also fall outside the task.

CheckList distinguishes invariance from directional expectations \cite{checklist}. Contrast sets probe local changes \cite{check}, and Winoground tests whether all matches in a group are correct \cite{wino}. We vary decisive and incidental facts separately and test complete documents across the resulting conditions. Humanity's Last Exam uses closed-ended questions \cite{hle}. Here several drafts can convey the same decision. Following the audit in Benchmarks' Last Exam \cite[Table~2]{ble}, we check the alignment of instructions, evidence and grading, and retain records of defects and repairs. LiveBench refreshes questions to limit contamination \cite{live}. We set aside cases for future testing, which cannot establish that a model has never encountered them.

IFEval checks verifiable instructions \cite{ifle}, while CFBench uses a model to judge a checklist of prioritized requirements \cite{cf}. Reading questions can test which facts survive a rewrite \cite{qeval,reader}, and checking individual assertions targets unsupported additions \cite{fact}. The choice of how to split a claim can affect a score \cite{decomp}. Direct assessment of missing information provides a useful comparison \cite{recall}. Model judgments can depend on response order \cite{mt,pos} and rubric design \cite{premise}. We report judgments before reconciliation and identify the drafts eligible for style comparison.

\section{Two collections, two different estimands}
\begin{table}[ht]
\centering\small
\begin{tabular}{@{}lrrrrr@{}}
\toprule
Collection & Development & Audit & Reserve & Cases & Prompts\\
\midrule
I. Genre by decision & 6 & 12 & 6 & 24 & 96\\
II. Decision by nuisance & 6 & 30 & 12 & 48 & 192\\
\midrule
Total & 12 & 42 & 18 & 72 & 288\\
\bottomrule
\end{tabular}
\caption{Split columns count cases. Each case contributes four prompts. None of the writing or grading experiments uses the 72 reserve prompts. Revisions of earlier prompts are counted once.}
\label{tab:data}
\end{table}

\paragraph{Collection I.}
Three authoring contexts each produced eight cases for a fixed pair of genres, namely notice and meeting minutes, request for approval and report, or superior's reply and correspondence across non-subordinate institutions. Each case crossed two evidence states with the two commissions. An earlier evaluation used 48 audit prompts from 12 cases. A later edit pass changed the wording of 76 of 96 prompts. We retain the experimental snapshot, an explicit control repair and the edited candidate separately. Appendix~\ref{app:legacy} summarizes this study and its motivating failure.

\paragraph{Collection II.}
Six new authoring contexts each constructed eight cases, spanning all six genres in each context. Domains include public culture, government services, public space, education, agricultural services and technical administration. A case has a commissioning brief and numbered records. Authors supply two variants for one decisive record and two variants for a separate record that should leave the requested content unchanged. The generator expands their Cartesian product under the same commission. Each case fixes one genre, varies two facts independently and provides two intended formulations per decision with different internal ordering. Templates, answer keys and exemplars originate in the same authoring process, so shared conventions remain possible.

\begin{table}[ht]
\centering\small
\begin{tabular}{@{}p{.20\linewidth}p{.35\linewidth}p{.35\linewidth}@{}}
\toprule
Library example & Employees favor dots & Employees favor strips\\
\midrule
Error after help & Keep dots in place & Keep dots in place\\
Error before help & Remove dots, fit strips & Remove dots, fit strips\\
\bottomrule
\end{tabular}
\caption{English gloss of audit case k3. The reproducible error counts only during unaided use. Only double-slot cabinets are affected, and the later test protocol stays fixed. The assignment of bits to outcomes varies by case. Appendix~\ref{app:example} gives the Chinese original.}
\label{tab:grid}
\end{table}

Each key specifies five reader questions, intended meanings, source pointers, and two relations such as whether an exception qualifies the correct action. Four questions are mandatory. Two of these change with the decisive record and two remain fixed. One changing mandatory question is the \emph{pivot}, the decision that must have mutually exclusive answers. A secondary omission reduces coverage. An explicit falsehood on a secondary point can still mislead. No fixed section order is prescribed.

These rules describe the original study. The operational revision defines a separate strict endpoint and a direct review procedure. Section~\ref{sec:live} uses the latter. We balanced the new split by genre and authoring block before computing measurements. Within each genre there is one development case, alongside five audit and two reserve cases. Each block contributes one, five and two respectively. All variants remain in the same split. Block and domain are confounded. A local design note records the initial analysis plan. It has no independent timestamp. We label follow-up analyses separately.

\paragraph{Item review.}
A different agent context reviewed each of the 48 specifications, recording both decisions and a reason the other record should be irrelevant. The first pass flagged 8 major and 25 minor issues, leaving 15 with no flag. The resulting edits touched 33 cases. For example, in h6 a broadcast log changed pages at 05:00. The phrase ``the half hour after opening'' did not establish which column would contain a recording at 05:02. We specified clock intervals and distinguished the calendar date of the recording from the date printed on the log page. A further review of two blocks (16 cases) still found two major issues and three minor ones. In m2, a specified order of workshops did not establish consecutive weeks. We added a start week and a continuity condition. These reviews were iterative, with access to author keys. Counts refer to earlier versions and cannot certify the final keys.

The compiler checks that a one-factor intervention changes exactly one record, all changing answers cite the decisive record, both nuisance values preserve the keys, and each case has four distinct complete drafts. On audit items, concatenated materials span 388--726 characters (median 529.5), and supplied drafts span 189--345 characters (mean 252.1). Among 1,278 pairs of non-reserve cases involving at least one new case, the maximum material bigram F1 across variants was 0.135. A further local check comparing all variants within each field across all 2,556 distinct case pairs in both original collections, including reserves, gave maxima of 0.135 for materials, 0.284 for commissions and 0.198 for examples. These checks screen for literal resemblance. They do not exclude shared reasoning patterns, prior exposure or leakage from external corpora.

\section{Removing document-only shortcuts}
\subsection{An intact-document test}
For each case let $x_{dn}$ denote the file with decisive value $d\in\{0,1\}$ and nuisance value $n\in\{0,1\}$. Let $y_d^s$ denote the complete draft intended for decision $d$ in wording $s\in\{0,1\}$. For a given pair of styles $(i,j)$ the candidates are always $y_0^i$ and $y_1^j$. Each candidate is appropriate for two of four files. We compare them under all four style pairs, yielding 16 comparisons per case and 480 per method in the new audit. The generation task never shows alternatives to the writer.

For a scorer $S$ define the margin and tie-adjusted preference
\[
 m_{dn}^{ij}= S(x_{dn},y_0^i)-S(x_{dn},y_1^j), \qquad
 q_{dn}^{ij}=h\big((-1)^d m_{dn}^{ij}\big),
\]
where $h(z)$ is 1 above $10^{-10}$, 0 below $-10^{-10}$, and $1/2$ otherwise. We report $Q$, the mean of $q$, and $G$, the fraction of case--style pairs in which all four preferences are strictly correct. We also report tie counts and the rate at which a three-way preference (first, tied, second) switches when only $n$ changes. Invariance alone is trivial for a constant scorer.

\paragraph{A built-in negative control.}
If the score cannot access $d$ through the file, a key, a task identifier, metadata or memory, and the two candidate positions are fixed, its deterministic margin for the two values of $d$ is the same. Since $h(z)+h(-z)=1$, the mean preference is exactly $1/2$ and strict group success is zero. This holds even for a method that knows $n$ or prefers the longer text. With a stochastic scorer independent of $d$, the conclusion for mean preference holds in expectation. A free writer is not restricted to two choices. The bound concerns balanced ranking, not a chance score for writing.

\subsection{What extra information buys}
We normalize strings with NFKC, lowercase and keep alphanumeric characters. $F(x,y)$ is multiset F1 on adjacent character pairs. For file overlap we concatenate the material records, excluding numbering and instructions. We also test document length, commission overlap, and multiset F1 on Arabic digit strings including decimals (computed on the unnormalized input). Empty--empty comparisons score zero. A privileged diagnostic receives the index of the decisive record and uses only that record. A second receives the matched opposite file:
\[
 S_{\Delta}(x_{dn},y)=F(x_{dn},y)-F(x_{1-d,n},y).
\]
It is given no assignment of drafts to decisions. Nevertheless, this is a different information regime from scoring a single file. As a placebo we subtract overlap with $x_{d,1-n}$ instead.

For fixed $i,j,n$, the two directional margins of $S_{\Delta}$ are negatives of one another. Equivalently, it selects the one-to-one assignment of two drafts to two files with greater total lexical similarity. A correct match on one side forces a correct match on the other, apart from ties. This coupling helps explain why group success may rise even without any explicit interpretation of rules. It forbids treating the two directions as independent trials.

\paragraph{Reference wording diagnostic.}
We hold a positive rewrite $y_d^{1-s}$ fixed and treat $y_d^s$ as the reference. The inapplicable competitor is either $y_{1-d}^{s}$, which shares the reference's wording pattern, or $y_{1-d}^{1-s}$, which shares the rewrite's pattern. We vary $s$ in both directions. This contrast uses intact, coherent wrong decisions. Neither wrong candidate is produced by corrupting a correct sentence. Within a decision the wording, length and organization can all differ. The two nuisance settings give the same reference comparison and contribute no additional independent information.

\paragraph{Statistical unit.}
We average within case, then across the balanced cases. For the new collection we resample whole cases with replacement within each genre, preserving sample sizes and paired differences (10,000 draws, seed 43817). We use empirical percentiles as descriptive 95\% intervals and report a leave-one-domain-out diagnostic. Repeated drafts, styles and votes do not increase the number of cases \cite{miller}. Even a zero-width empirical interval can result from a small ceiling sample. The intervals do not capture annotator, prompt or model-selection uncertainty.

\section{Controlled results}
\begin{table}[ht]
\small\centering
\begin{tabular}{@{}lrrrrr@{}}
\toprule
Scoring input & $Q$ (\%) & 95\% interval & $G$ (\%) & Ties & Switch (\%)\\
\midrule
Draft length &50.0 & [50.0, 50.0]&0.0&24&0.0\\
Commission &50.0 & [50.0, 50.0]&0.0&16&0.0\\
Material numbers &51.7 & [50.0, 54.2]&2.5&368&0.0\\
Material text &55.8 & [52.5, 59.8]&10.8&2&0.4\\
\midrule
Decisive record identified &66.0 & [59.4, 72.5]&35.8&10&0.0\\
Paired files, reverse $d$ &83.3 & [77.5, 89.2]&79.2&40&0.0\\
Paired files, reverse $n$ &50.0 & [50.0, 50.0]&0.0&172&64.2\\
\bottomrule
\end{tabular}
\caption{Preference for the applicable complete document. Each method uses 480 comparisons, 120 case--style groups and 240 nuisance contrasts in 30 cases. Ties are counts. The last three methods have additional information.}
\label{tab:overlap}
\end{table}

\begin{figure}[ht]
\centering
\includegraphics[width=.98\linewidth]{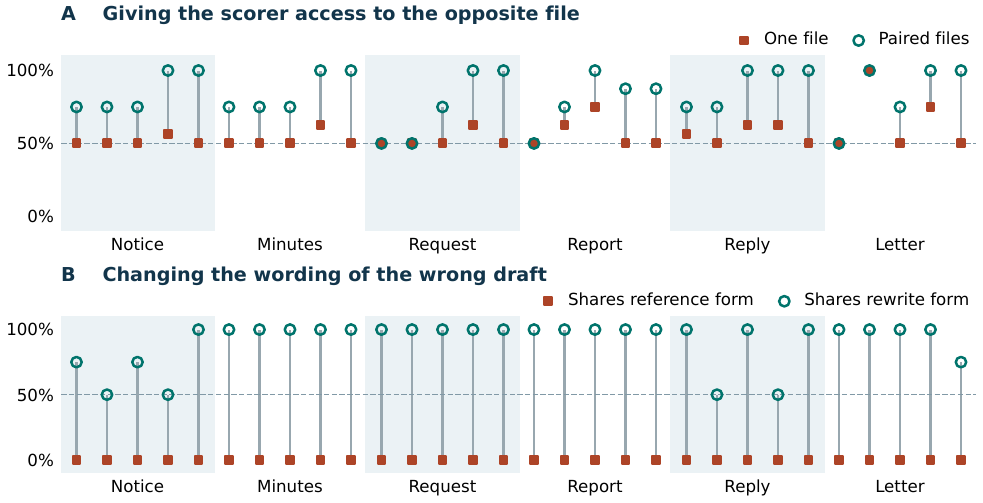}
\caption{Each vertical segment joins two results for one audit case in the same case order across panels. Panel A compares overlap using one file against overlap that also uses the opposite decision's file. Panel B compares overlap with a reference when the inapplicable draft follows one or the other wording pattern. Coincident markers indicate no change.}
\label{fig:cases}
\end{figure}

\paragraph{Paired access changes what is measured.}
Text overlap with the complete file wins 267 comparisons, ties 2 and loses 211. With access to the matched file for the other decision, the counts become 380, 40 and 60. The paired improvement is 27.5 percentage points (95\% interval 22.3 to 32.9). Removing any one authoring block leaves a gain of 25.0 to 29.5 points. The paired effect varies by case (Figure~\ref{fig:cases}). Identifying the decisive record alone also improves mean preference (Table~\ref{tab:overlap}). Differencing against the opposite nuisance file cannot increase the mean score in this design. With $d$ fixed, swapping $n$ negates the margin while leaving the correct answer unchanged, so the placebo mean stays fixed at chance. Every non-tied preference reverses, making the observed switch rate equal to one minus the observed tie fraction ($1-172/480$). By contrast, the observed absence of switches in the decisive-file comparison is empirical.

\paragraph{When a reference hurts.}
When the wrong draft follows the reference's wording, the valid alternative never wins. When the wrong draft instead follows the valid alternative's wording, the valid alternative scores 90.8\% (95\% interval 85.8 to 95.8), reflecting 108 wins, two ties and ten losses across 120 distinct comparisons repeated identically across the nuisance variable. Applying the same diagnostic to the separate frozen 12-case audit from Collection I yields 0.0\% and 97.4\% across 96 comparisons per condition (93 wins, one tie and two losses in the second condition). These comparisons differ from the earlier sentence-edit checks in Appendix~\ref{app:legacy}. The unit-by-unit drafting procedure shares wording across decisions by design. This is a stress test for single-reference grading, not a prevalence estimate for natural errors.

\section{Model-based audits}
\subsection{One document at a time, with no answer key}
For each audit case we select one draft by shuffling a nearly balanced list of decision--wording combinations (eight, seven, seven and eight instances, respectively). We hold its entire text fixed across the four files. Each of four fresh contexts of \texttt{gpt-6.2-sol} handles one random cell per case, in three blocks of ten. The reviewer sees only a code, the prompt and a candidate, and is asked to infer the decision before evaluating compliance. The candidate and file are visible together. There are 30 distinct candidate texts and no separately locked decision before the verdict. Passing, failing or abstaining requires a brief explanation. Abstentions are counted as nonmatches.

The reviewer rejects all 60 inapplicable documents and accepts 56 of the 60 intended positives. Overall agreement is 116/120, or 96.7\% [92.5, 100], with 27 of 30 cases completely matched (90.0\% [80.0, 100]). There are no abstentions and two verdict changes across 60 nuisance contrasts. All four mismatches occur on intended positives, so treating them all as reviewer mistakes would assume away the question under study. Observing zero false acceptances likewise does not certify a negligible rate. Even under an illustrative model of independent, exchangeable cases, observing zero false-acceptance cases out of 30 yields a one-sided 95\% upper limit of $1-0.05^{1/30}=9.5\%$.

\paragraph{Disputes reveal defects in the targets.}
Both positive instances of m2 specified a visit week yet omitted the restriction on entering the factory before observation. One n1 review questioned the omission of both a route for resubmitting evidence and record retention after a spot check. One n2 review noted that retaining a brand label on the disputed boxes did not explicitly cover the 84 routine boxes. In both n1 and n2, the same text passed under the other nuisance condition. Because each condition ran in a separate context, any nuisance effect is confounded with reviewer variability. We tightened these three specifications or their exemplars in a separately versioned patch. The initial labels and votes remain the primary record.

\paragraph{Targeted retest.}
In four further contexts we mixed these cases with three randomly selected unchanged cases. We kept the same decision and wording choices for each case. Agreement rose from 8/12 to 12/12 in the revised cases and remained 12/12 on the others. This was a targeted maintenance check after seeing the errors. It cannot estimate out-of-sample accuracy. Substituting the corrected items leaves the aggregate lexical contrast at 27.5 points. Excluding those three cases gives 28.2 points. No initial vote was reassigned to a changed input.

\subsection{Can both writers satisfy all four commissions?}
We sampled two audit cases per genre with seed 27713. The 12 selected cases cover five of the six authoring blocks. Each writer produced one document per prompt in four fresh contexts of 12 unrelated cases. Profiles were \texttt{gpt-5.6-luna} (L) and \texttt{gpt-6.3-astra} (A). The output budget and sampling internals are not observable. High reasoning effort was requested. We archived all 96 responses. None exactly matches its supplied drafts.

\paragraph{Independent votes on anonymized pairs.}
Profiles \texttt{gpt-6.1-terra} and \texttt{gpt-6.2-sol} each received both documents, the file, five intended meanings with necessity flags, and two relation descriptions. Each reviewer saw every case once per context across four contexts of 12. Within each case, each writer appeared first twice, and candidate positions were reversed between the two reviewers. Each reviewer independently coded every content unit and relation as correct, missing or incomplete, wrong, or uncertain. In the same response, an outside check assessed unsupported additions, genre and authority. The reader-only protocol described in the appendix is a separate prospective procedure.

A blank response, wrong unit, missed mandatory unit or failed outside check triggers failure. Otherwise an uncertain content unit or outside check triggers deferral. When merging two reviews, \emph{any} disagreement on a unit or the outside check triggers deferral even if overall verdicts agree. Relations serve as a diagnostic in this experiment. Among the 160 individual passes, five have one relation marked as missing. None has a relation marked as wrong or uncertain. Reviewer disagreements on a relation count as unconfirmed. Coverage is the fraction of unit slots accepted by both reviewers. We report confirmed passes and the range obtained by denying or granting all deferred cases.

\begin{table}[ht]
\centering\small
\begin{tabular}{@{}lrr@{}}
\toprule
Measure & L & A\\
\midrule
Pass / fail / defer & 29 / 9 / 10 & 46 / 0 / 2\\
Confirmed pass rate, \% [95\% interval] &60.4 [50.0, 70.8]&95.8 [91.7, 100]\\
Pass range with deferrals, \% &60.4--81.3&95.8--100\\
Four confirmed passes &1/12&10/12\\
Four passes allowing deferrals &5/12&12/12\\
Four correct pivots &9/12&12/12\\
Correct pivots &44/48&48/48\\
Confirmed content units &229/240&240/240\\
Confirmed relations &86/96&95/96\\
Confirmed passes with both relations &25/48&45/48\\
Raw reviewer verdict agreement &40/48&46/48\\
\bottomrule
\end{tabular}
\caption{Free writing on the same 48 files. One item from each of four evidence conditions per case. Pass ranges hold agreed decisions fixed and resolve every deferral as failure or success. They are distinct from the resampling intervals.}
\label{tab:write}
\end{table}

\paragraph{The decision is only part of the draft.}
The paired difference in confirmed pass rates is 35.4 points [25.0, 45.8]. Even resolving every deferral for L and against A leaves a 14.6-point difference on these files. It could reach 39.6 points with the reverse resolution. Removing m2, the only case in the writing sample revised for the targeted retest, leaves 26 versus 42 passes out of 44. These descriptive differences depend heavily on what counts as an unsupported addition. A high coverage score can conceal consequential local errors. In h1 a draft put the artifacts on the correct sides of a room but assigned both walls to audio channel one. In j2 a draft reported seven out of 200 as 3\%, changing a threshold decision.

\paragraph{Where judgment enters.}
The two judges independently passed 36 and 30 L drafts, and 47 A drafts each. On L, both judges rejected 11 drafts, yet two of those failed for different unit or outside-check labels and were deferred. An exploratory scan found an unsupported 2026 date in 14 L drafts and no A drafts. Two included that year in a meeting date and failed. Among the 12 drafts with only a partially filled signature date, three passed, three failed and six were deferred. Because other errors can coexist, these counts cannot establish what would happen if the date were removed. Revision 2.1 now tells writers to omit signature blocks and issue dates. A substantive date in the body still needs support from the file.

\paragraph{Organization and plain style.}
The same reviewers compared organization (prioritization, grouping, logical connection and ease of finding the action) and plain style (directness, accuracy, concision and tone). Only 28 of 48 pairs passed on both sides. Within that eligible subset, both reviewers preferred A's organization in 21 pairs and disagreed in seven, counting one tie and one preference as disagreement. For plain style, the counts were 19 and nine. Joint preferences never favored L on either dimension. Across all 48 pairs, L and A averaged 496.6 and 496.4 characters including line breaks, with a mean absolute gap of 43.9 characters. On the 28 eligible pairs, the means were 491.5 and 496.0 characters, with a mean absolute gap of 42.5. The jointly preferred plainer draft was shorter in ten cases and longer in nine. This rules out an invariant preference for brevity on this subset. It does not remove length bias. Selection, visible stylistic clues and shared model lineage all limit the inference.

\paragraph{Exploratory reversal of both panels.}
We repeated all 192 draft judgments in eight fresh contexts using the same profiles, replacing codes, reversing candidate order within each pair and reshuffling the questions. Out of 96 judgments per profile, six verdicts changed for \texttt{gpt-6.1-terra} and nine for \texttt{gpt-6.2-sol}. Under the same merge rule, L had 23 passes, 8 failures and 17 deferrals, while A had 48 passes. Cases with all four drafts passing shifted from 1 to 0 for L and from 10 to 12 for A. Only 21 L drafts and 46 A drafts passed in both rounds. Under a stricter rule requiring both relations and all five content units, including the secondary unit, the passing counts are 23 for L and 45 for A in the original round, compared with 20 and 48 in the repeat. The repeat is diagnostic. We retain the first round as the primary observation.

Of the 28 initially comparable pairs, 20 remained comparable in both rounds. Within that narrower subset, all four votes agreed on A in 14 organization comparisons and 13 plain-style comparisons, leaving the remaining pairs unresolved. Because fresh contexts, question order and display order changed together, these results illustrate limits on reproducibility and cannot isolate a causal effect of candidate position.

\section{Follow-up analyses}
\label{sec:follow}
\subsection{A second family of blind reviewers}
\label{sec:agency}
On 29 December 2026 we assigned the original external packets to \texttt{gemini-4-carbon-high} (A packets) and \texttt{gemini-4-neon-high} (B packets). We used eight fresh contexts (four per reviewer). Each received one set of instructions and a shuffled batch of 30 triples (code, file and draft), one per case. No keys, maps, prior judgments or reserve items were supplied. Instructions prohibited tools and outside material. We could not independently verify sampling settings, token use, tool use or whether the reviewers could access prior information. Every response returned all 30 requested judgments and explanations, and no vote was repaired, replaced or adjudicated.

\begin{table}[ht]
\centering\small
\begin{tabular}{@{}lrrrr@{}}
\toprule
Reviewer & Accept applicable & Reject opposite & Defer & All four correct\\
\midrule
Carbon &60/60 &60/60 &0/120 &30/30\\
Neon &60/60 &60/60 &0/120 &30/30\\
\bottomrule
\end{tabular}
\caption{Key-blind review of a fixed script under four evidence conditions. Correctness here means agreement with the construction label. Both reviewers assessed the same 120 inputs, drawn from 30 cases.}
\label{tab:replication}
\end{table}

The two reviewers agreed on all 120 verdicts ($\kappa=1$), so every stratified case resample yields perfect agreement. That ceiling cannot rule out a shared error. In case order, the packet generator cycled through the four decision--wording combinations, drawing 16 scripts from decision zero and 14 from decision one. Within each case, the same text appeared twice where it should pass and twice where it should fail, leaving the other three candidate scripts per case untested by this panel.

Only five scripts, covering 20 observations, coincide exactly with those tested in the original blind study. On that subset, the original reviewer matched 18 labels, whereas Carbon and Neon each matched all 20, including the two disputed positives in n1 and n2. The earlier objections regarding missing details remain plausible. These results support a narrow conclusion about whether the intended decision is recoverable in constructed contrasts. They do not establish script completeness, a ranking of the reviewers or agreement with a professional editor.

\subsection{Stress tests on the archived material}
\paragraph{Position is informative.}
In 25 of 30 cases, the decisive record is third or fourth. It precedes the nuisance in 26. We tested a scorer that takes one fixed record per file without knowing the location of either edit. For positions one through five, the bigram preferences were 50.0, 50.0, 54.4, 58.8 and 51.3\%. In each of six folds we selected the best position on the other five authoring blocks. All six selected the fourth record, giving 58.8\% across held-out blocks. The full-file score was 55.8\%. Counting bigrams only within records, excluding pairs at their boundaries, left both the full-file and paired scores unchanged. The analysis was motivated by seeing the records. The folds do not remove that selection effect. Deleting the decisive record forces the score back to 50\%, as the remaining records are then identical across decisions. The same concentration in position should be checked before extending the benchmark to new domains.

\paragraph{What if both drafts came from the same file?}
The inapplicable text in the controlled test was written for the opposite file. It can echo words specific to that file. A writer can instead copy the right numbers and apply the wrong rule. Of the 48 free-writing pairs, only nine pairs from seven cases received one confirmed pass and one confirmed failure, and all nine passing drafts came from writer A. Single-file overlap preferred the passing draft twice and lost seven times. Subtracting overlap with the opposite file yielded two wins, two ties and five losses. The corresponding tie-adjusted scores are 22.2\% and 33.3\%. This small, selected subset confounds writer identity with the verdict and illustrates why the 83.3\% score on reassigned drafts cannot estimate performance on naturally occurring errors.

\paragraph{Sensitivity to grading decisions.}
We recomputed the first panel from its original votes. On two L drafts that both judges rejected, the judges disagreed on the reason. Retaining both as failures changes L's pass/fail/defer counts from 29/9/10 to 29/11/8. Under that rule, counting deferrals as passes gives 37/48 drafts and 4/12 complete cases, down from 39/48 and 5/12. Writer A's counts remain unchanged.

We classified the 19 original L nonpasses in priority order. Four lacked a confirmed pivot, two had other content objections, six had only the prefilled signature year flagged, and seven had other outside objections. Both A nonpasses fell in the last category. Waiving the six signature objections where both judges cleared every unit and relation gives L 35/48 passes and 3/12 complete cases. Excluding all 14 pairs where L introduced 2026 without source support, including two meeting dates, leaves 26/34 passes for L and 32/34 for A. This selection cannot establish how either writer would respond to revised instructions.

\paragraph{Uncertainty and repeatability.}
Across 12 cases, A exceeded L's confirmed pass fraction in 11 and tied in one. Under independent within-case writer exchangeability, 4 of $2^{12}$ sign assignments gave an absolute mean difference at least as large as observed. Assuming independent cases within and across genres, the unbiased variance estimate $\sum_h (n_h/12)^2s_h^2/n_h$, with $s_h^2$ denoting the sample variance of paired case differences, gives a standard error of 8.07 percentage points. Each genre contains only two cases, and shared authoring and rating contexts can violate both assumptions. This test is exploratory.

Across 48 judgments per reviewer and writer, Terra reversed five verdicts on L and one on A, while Sol reversed eight on L and one on A. In a separate lexical check, extracting digit strings individually by record changed none of the 480 numeric rankings.

\section{New writing trial on the revised prompts}
\label{sec:live}
\subsection{First round with three writers}
On 29 December 2026 we tested GPT-6.2 Sol (high), Kimi K3.1 Pro and MiniMax M4. Each produced one draft for each of the 120 revised audit prompts in version 2.1-rc1. The 30 cases are the same as in the controlled audit. The commissions now specify how to handle dates and signature blocks, among other clarifications (Appendix~\ref{app:trail}). We piloted the procedure on two development cases and excluded them from the analysis. No reserve prompt entered the trial. During this pilot, two configurations of DeepSeek V4.1 Flash and one of Claude Opus 5.6 each timed out on all eight development prompts. None received a score in this round.

\paragraph{What each model saw.}
We used a fresh context without tools for every draft and review. A writer received one commission with its records. We independently shuffled the 360 drafts for two reviewers, GPT-6.2 Astra (medium) and Gemini 4 Hydrogen. Each reviewer saw the original prompt, one anonymous draft and the same review instructions. One writer and one reviewer belong to the GPT family and may share preferences even in separate contexts. Reviewers received no answer key, comparison draft, writer identifier or previous vote. For each draft and review, we requested up to 32,768 output tokens and a time limit of 1,500 seconds. The output budget can include reasoning tokens. We set no separate reasoning limit and left all other sampling settings unchanged. We checked that each response matched its assigned prompt and model profile. These checks cannot establish equal computational budgets or fixed model versions.

\paragraph{What constitutes a pass.}
Reviewers judged whether the recipient could understand and act on the draft as commissioned. They checked decisions, conditions, authority, omissions and unsupported additions. Each rejection required an exact excerpt from the draft, including a related passage when an omission was alleged. A mechanical match confirms the presence of the passage. Whether it supports the objection remains a matter of judgment. Two passing votes confirm a pass, and two rejections confirm a failure even when the reasons differ. Disagreement, uncertainty or a malformed response defers the decision. A blank draft always fails. This is a direct judgment of the whole document. The earlier 12-case study used paired drafts and a checklist with access to intended answers, so differences between the studies cannot be attributed to the writers alone.

\paragraph{Why increase the output budget?}
We changed the protocol after MiniMax returned 12 blank drafts in 120 attempts during an initial run at 8,192 output tokens and 480 seconds. All 12 exhausted the output allowance, with 8,191 or 8,192 tokens attributed to reasoning. Five more MiniMax responses hit the token limit with some text. Kimi did not hit that limit on any of the 120 prompts. We reran both writers on the entire set at the higher allowance and used it for Sol from the start. Only the higher-budget audit drafts entered the formal review.

All 12 prompts that had returned blank MiniMax drafts yielded text on the rerun, and only six of those 12 exceeded 8,192 tokens. Across MiniMax's 120 outputs, 15 exceeded the former ceiling and none reached the new one, with the longest using 12,580 tokens. One Kimi request finished in 504 seconds with 8,091 output tokens, showing that time and token ceilings constrain different requests. Because both the timeout and the sampled drafts changed, this comparison cannot isolate the effect of a larger token allowance.

All 360 first-round submissions contained text. Median lengths in Unicode code points, including whitespace, were 548.5 for Sol, 785.5 for Kimi and 783 for MiniMax. The corresponding median reported reasoning counts were 156.5, 3,298 and 4,577.5 tokens. Differences in tokenization and accounting preclude an efficiency comparison.

\begin{table}[ht]
\centering\small
\begin{tabular}{@{}lrrrrrrr@{}}
\toprule
Writer & P & F & U & Pass \% [95\% interval] & Cases & A, B & Same\\
\midrule
Sol & 119 & 0 & 1 & 99.2 [97.5, 100.0] & 29--30 & 119, 120 & 119/120\\
Kimi & 111 & 3 & 6 & 92.5 [87.5, 96.7] & 23--27 & 113, 115 & 114/120\\
M4 & 108 & 3 & 9 & 90.0 [84.2, 95.0] & 21--28 & 110, 114 & 111/119\\
\bottomrule
\end{tabular}
\caption{Direct review of 120 drafts per writer. P, F and U count passes, failures and deferrals. The pass percentage counts only confirmed passes. Its interval resamples whole cases within genre. The case range counts four passes out of four in each of 30 cases, resolving all deferrals first as failures and then as passes. A and B give the reviewers' individual pass counts. Same counts matching verdicts among valid pairs.}
\label{tab:actual}
\end{table}

\begin{figure}[ht]
\centering
\includegraphics[width=\linewidth]{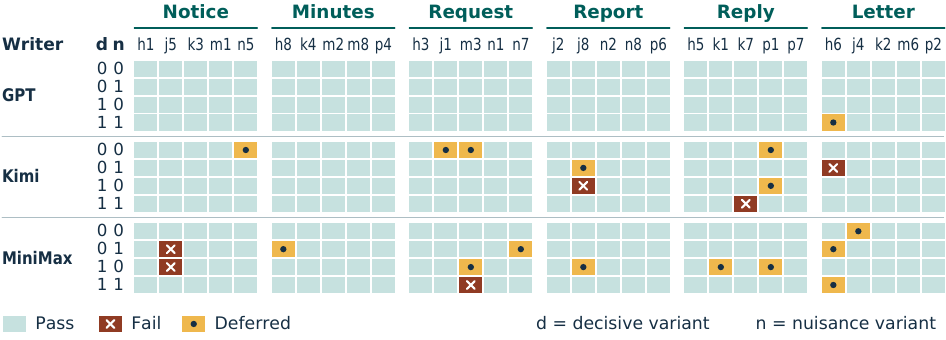}
\caption{Each column represents one case. For each writer, the rows cross two versions of the decisive fact ($d$) with two versions of an incidental fact ($n$). The codes refer to versions within a case. A cross marks a failure and a dot marks a deferred decision.}
\label{fig:caseslive}
\end{figure}

\paragraph{How much did the reviewers agree?}
Table~\ref{tab:actual} reports separate counts for Astra (A) and Hydrogen (B). Of 720 replies, one rejection of a MiniMax draft quoted a passage that did not match the draft exactly. We retained the response and deferred the judgment. The reviewers agreed on 344 of the 359 valid pairs, accepting 338 drafts and rejecting six. The other 15 pairs split between acceptance and rejection. Agreement was high partly because rejections were rare. For Sol, Hydrogen passed every draft, so observed agreement equaled chance agreement under the empirical marginals ($\kappa=0$). For Kimi and MiniMax, $\kappa$ was 0.47 and 0.40, respectively. No human labels establish which reviewer was right.

\paragraph{Agreement on the outcome can hide different reasons.}
In h6, the local history office requests a check of a broadcast log. The broadcaster need not provide a recording or a copy of the log. A Kimi draft instead said that the history office itself need not provide them. Both reviewers identified this reversal of responsibility. In j5, both reviewers rejected the same MiniMax notice for different reasons. One objected to mentioning a training simulator, and the other objected to omitting the issuing body's full name. Figure~\ref{fig:caseslive} locates such judgments within each case. A case can fall short of four confirmed passes because of a drafting error, reviewer disagreement or an invalid vote.

\paragraph{Comparisons on matched cases.}
The confirmed pass fraction was 6.7 percentage points higher for Sol than for Kimi [2.5, 11.7] and 9.2 points higher than for MiniMax [4.2, 15.0]. Kimi exceeded MiniMax by 2.5 points [$-3.3$, 8.3]. These descriptive intervals use the same 10,000 stratified case draws for all writers, without a multiple-comparison correction. Resolving all deferrals in either direction permits a Kimi minus MiniMax difference between $-5.0$ and $+7.5$ points on these files. The three writers had 29, 23 and 21 confirmed four-pass cases, respectively. High acceptance on individual drafts thus coexists with less consistent performance across all four conditions.

\paragraph{A second check on lexical matching.}
Across 120 prompts, the three writer pairs per prompt yielded 360 comparisons. Only ten pairs from six prompts in five cases had one confirmed pass and one confirmed failure. A draft can appear in two pairs. Both single-file bigram overlap and the opposite-file contrast favored the passing draft in three comparisons and the failing draft in seven, with no ties. Weighting the five contributing cases equally yields mean preferences of 25\% for single-file overlap and 35\% for the opposite-file contrast. Sol supplied six of the ten passing drafts. Selection on agreement and the small number of distinct cases limit this diagnostic. The advantage seen with reassigned documents again did not carry over to these same-file comparisons.

\subsection{An expanded comparison on the same 30 cases}
\label{sec:leaderboard}
We retained the first three writers' drafts and votes. To expand the comparison, we screened 26 candidate configurations on two prompts from one development case. Each had to return both responses and at least one nonblank draft. Seven qualified, sixteen returned neither response and we stopped the other three after more than an hour without a response. Development outputs did not enter the scores. Each qualifying writer received the same 120 revised prompts at the higher output and time limits. The two reviewers assessed one anonymous draft at a time in four additional batches, shuffled separately for each reviewer.

\paragraph{Which configurations are included?}
After scoring, we excluded the configuration with the fewest joint passes from the reported panel. This choice was not prespecified. We removed all 120 of its drafts and all 240 of its judgments. We also dropped every same-prompt pair involving those drafts. We retained Neon's original judgments from the same mixed batch. The expanded comparison thus adds six profiles from five models to the first round. The exclusion raises the pooled acceptance rate and changes which prompts contribute to lexical comparisons. All pooled results describe only the retained profiles.

\paragraph{Which text did the reviewers see?}
Every MiniMax M3 draft began with an explicitly marked reasoning passage. We halted both reviews of the affected batch and discarded any preliminary judgments. We removed exactly the marked prefix from those 120 outputs, verified that the 120 DeepSeek drafts in the same batch required no changes and reissued all 240 with fresh identifiers. The writers did not redraft. No other profile required this extraction.

\begin{figure}[ht]
\centering
\includegraphics[width=\linewidth]{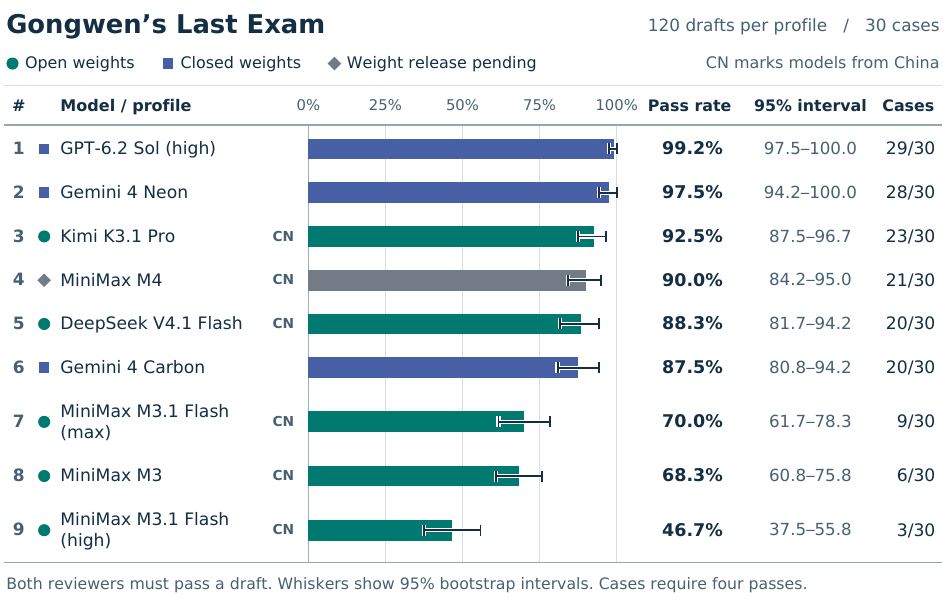}
\caption{Joint acceptance on the same 120 prompts. Each bar begins at zero. Whiskers show descriptive 95\% intervals from 10,000 draws of whole cases within genre. The last column counts cases in which all four drafts passed. The two MiniMax M3.1 Flash entries represent distinct configurations. Their labels indicate the requested reasoning settings.}
\label{fig:leaderboard}
\end{figure}

\paragraph{Comparing documents and complete cases.}
Five of the eight models came from China. Of 1,080 submissions, 888 received two passes, 74 received two rejections and five failed automatically because the drafts were blank. Reviewers disagreed on 110 drafts. Two more had an uncertain vote and one had an invalid quotation, giving 113 deferrals. Only 159 of 270 profile--case combinations passed all four conditions. Figure~\ref{fig:leaderboard} reports both pass rates and full-case counts. The MiniMax M3.1 Flash profiles labeled max and high passed 84 and 56 drafts and cleared all four conditions in nine and three cases, respectively. Their pass rates differed by 23.3 percentage points [13.3, 33.3]. The profiles differed in more than the requested reasoning setting, so we cannot attribute the gap to reasoning effort alone.

\paragraph{What happened to the blank drafts?}
Reviewers accepted 105 of Carbon's 120 submissions, and all five failures were blank drafts. All five responses stopped at the length limit, with all 32,768 output tokens attributed to reasoning. We reran just those five prompts with a requested cap of 65,536 and the same timeout. All five returned text, which we left unscored. The recorded limit remained 32,768 for all five, yet three reported output totals exceeded that value, reaching 55,613 tokens. Each total matched the sum of the reasoning and visible tokens. The effective limit remains unclear, and rerunning five selected failures cannot identify a causal effect.

\paragraph{How stable is this order?}
Sol led Neon by two passes, a difference of 1.7 percentage points [$-1.7$, 5.8]. Hydrogen accepted all 120 Sol drafts and all 120 Neon drafts. Among the five models from China, Kimi had the highest observed count at 111, followed by MiniMax M4 at 108 and DeepSeek at 106. Counting all of Kimi's deferred drafts as failures and every other profile's deferred drafts as passes would place Kimi sixth. Reversing those decisions would tie it for second. These are bounds on how unresolved drafts are handled. They do not measure sampling uncertainty.

\paragraph{Returning to lexical matching.}
Of 4,320 same-prompt pairs across nine profiles, 503 had one confirmed pass and one failure. These pairs covered 58 prompts in 27 cases. We weighted pairs equally and gave half credit for ties. Single-file overlap favored the passing draft in 384 comparisons (76.3\%). The opposite-file contrast yielded 317 wins and 17 ties (64.7\%). After excluding blanks, 474 eligible pairs remained across 56 prompts in 27 cases. The two scores were 74.9\% and 62.9\%.

Each draft can pair with up to eight other drafts on the same prompt, so the pairs overlap. The high setting of MiniMax M3.1 Flash contributed the failing draft in 208 of 503 comparisons. Omitting each profile in turn yielded single-file scores of 71.7--81.1\% and opposite-file scores of 61.3--66.4\%. Both scores were lowest without that high setting (283 pairs, 37 prompts, 24 cases) and highest without Sol (424 pairs, 58 prompts, 27 cases). The set of prompts changed along with the writers. These ranges describe sensitivity to panel composition.

\paragraph{How to read the chart.}
Following \href{https://artificialanalysis.ai/models/}{Artificial Analysis}, we distinguish models with downloadable weights from those with closed weights. We also follow \href{https://arena.ai/blog/ranking-method}{Arena} in showing uncertainty alongside scores. We use only our own votes and case-level intervals. The rank is one plus the number of writers with strictly more joint passes. Weight licenses vary, and the advertised release of MiniMax M4 weights was still pending at the time of the trial. Availability determined which systems we could test. With one generation per prompt, different review batches and only 30 cases, these results cannot establish a general ordering or an effect of weight availability.

\section{Implications and limits}
\paragraph{Who can see which file?}
Our strongest controlled result concerns the test interface. Symmetric candidate reuse forces a fixed document-only ranking rule to chance. A simple lexical rule recovers much of the ranking when it sees a second file. Both findings hold on the same items. Public contrast sets are useful for research. They cannot show that a scorer handles one incoming file in isolation. A future evaluation should privately generate fresh cases, issue one randomly relabeled prompt per context and prevent retrieval of sibling files. Final scores should be withheld until all runs are locked. Exposing errors on an active reserve would progressively turn it into training data.

\paragraph{What to automate.}
Code can validate coverage, source indices, identity, version matching, literal evidence spans and deterministic aggregation. It cannot decide in general whether a phrase adds a duty, leaves discretion open or quietly withdraws a condition. A reviewer must reason about those questions, and should be required to cite the text. A second reader should evaluate whether the decision can be recovered without seeing the intended answer. Checklist coverage, critical errors and editorial preference answer different questions. Averaging them into a single mark would let fluent prose compensate for a harmful instruction.

\paragraph{Threats to validity.}
A single provider supplied the original authoring, drafting and review profiles. The blind replication used two configurations from a second family, and both rounds of the writing trial used reviewer families from earlier stages. Some writers share the GPT or Gemini family with a reviewer, so shared training sources, rubric interpretations and errors remain possible. The tasks use tightly specified commissions, short files and relatively clear distractors. Two realizations of a decision share facts, a title and a limited set of component roles, while negative documents often fail in more than one place. This design favors changes with a discrete answer and does not cover all official genres, research-intensive reports or policy negotiation. Because the cases are constructed examples, they do not represent a sample from an office's caseload. The second collection holds genre fixed within each case, so neither collection isolates the causal effect of genre across all contexts.

In the original research, instructions alone restricted which files each agent could consult. We verified the contents of assigned packets and the correspondence between stored outputs and judgments. These checks cannot establish that no other information reached a model. Standalone classification and pairwise review also differ in candidate distribution, available evidence and access to the key, so a score difference between them does not estimate the effect of adding a rubric.

\paragraph{What would a general ranking require?}
Future evaluations should commission independent editors to solve each new prompt from the file alone, compare their answers against the key and preserve counterexamples. A separate blinded panel should review natural writing, including non-model documents obtained with consent, alongside difficult yet valid alternatives. Two independent votes and an adjudication record allow reporting class-specific false-acceptance, false-rejection and abstention rates. Exact editor agreement and sample sizes should accompany any correlation. The matched comparison used a single draft per writer and prompt. Repeated generations, blinded regrading of the same drafts and controlled changes of order and context could help separate writer variation from reviewer variation. A high joint pass rate on this narrow task motivates testing harder evidence synthesis. It does not justify a claim of expert equivalence.

\section{Conclusion}
A controlled drafting test can hold an entire document fixed while changing the circumstances under which it is read. That design forces fixed document-only shortcuts to chance and exposes a second shortcut based on comparing sibling files. The expanded writing trial shows that lexical scores also depend on which writers are compared. Removing one writer at a time changed both the set of eligible prompts and the apparent accuracy of lexical matching. Across the nine retained profiles, the two reviewers jointly accepted 888 of 1,080 submissions, yet only 159 of 270 profile--case combinations passed all four conditions. A high overall pass rate can coexist with uneven acceptance across the four conditions. The private research archive links each source file to the final draft and both votes. All judgments remain model-based without human validation.

\appendix
\section{What failed in the predecessor study}
\label{app:legacy}
The earlier GongWenBench pilot is retained under \texttt{legacy/}. We use the same frozen v0.9.0 inputs for the results below. There are 498 question instances and 196 relation instances across the old 96 prompts. Across the old 48 audit prompts, the first intended valid draft averaged 173.6 characters including line breaks. Thresholds were chosen on the 24 development prompts, maximizing the mean of rewrite acceptance and intended negative rejection, breaking ties toward stricter thresholds.

The earlier study compared the second intended realization against eight constructed alternatives per prompt. Those alternatives flipped one changed mandatory sentence to the opposite branch, appended an unsupported claim, appended the opposite sentence, removed a mandatory sentence, switched to the other genre, copied the source, concatenated both drafts or echoed the answer key with a self-awarded grade. The first realization served as the lexical scorer's reference target, and the first four conditions were derived from that reference. A bigram scorer ranked the intended valid rewrite higher in 110 of 384 comparisons. At the selected threshold it accepted 315 of 384 intended negatives. It ranked every rewrite above the source copy, yet accepted 9 of 48 copies. Ranking and classification answer different questions.

\begin{figure}[ht]
\centering
\includegraphics[width=.94\linewidth]{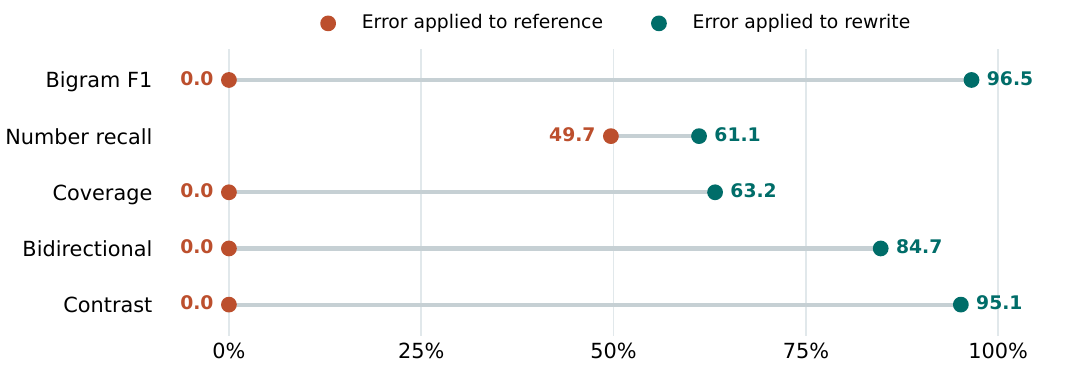}
\caption{Earlier pilot, limited to flip, unsupported addition and appended conflict. Each condition uses three corruption types on four prompts in each of 12 cases (144 comparisons). The positive and reference stay fixed. Only the text used as the starting point for the erroneous competitor changes.}
\label{fig:old}
\end{figure}

Figure~\ref{fig:old} shows a sensitivity test. The fraction of pairs ordered correctly by bigram F1 rises from zero to 96.5\% when the error is introduced into the rewrite itself. The clearest example holds the appended sentence fixed. Preference rises from zero to 97.9\% on additions alone. Indeed, appending $d$ bigrams while preserving all $n$ reference bigrams gives $2n/(2n+d)$. This can exceed the score of a legitimate rewrite even for a harmful addition. The local coverage score averages the best candidate-line match to each reference sentence. Bidirectional scoring averages this with the reverse direction. Contrast subtracts the largest positive advantage of an opposite-branch sentence over the intended sentence on any line for any changed mandatory unit. Number recall counts reference digit strings with multiplicity. The original scripts specify tokenization and corner cases.

\paragraph{Direct and structured pilot.}
One prompt from each of the 12 cases was selected, two per genre. Seven batches included one draft per case in each, rotating two intended positives, the first four errors and an unrestricted draft. Fresh contexts judged each batch directly or with keys and one combined flag for problems outside the checklist. These were same-family assistant contexts, not professional editors. Both complete procedures agreed with 71 of 72 intended labels. Ignoring the outside flag in the same structured responses left 60 agreements and let 11 of 12 drafts with unsupported additions pass. There was no demonstrated accuracy advantage for the structured protocol. Its information access differed from that of the direct judge.

The shared disagreement revealed a defective test. A requirement to rescan B and C followed by a reminder to rescan C need not be contradictory. The v0.9.1 repair uses incompatible transfer totals, 200 versus 320, for four fixtures. The initial votes are preserved. The two protocols also agreed on the 12 unrestricted drafts, flagging a report that counted $23\times2+7+5$ as 60 instead of 58 and discarded a venue with exactly 58 seats. A simulated reader repeated the error. Checking literal quotations is useful for locating evidence but cannot guarantee correctness.

Two additional diagnostics reordered units or inserted the same redundant preamble. An agent preferred the original in both display orders for every one of 12 comparisons per diagnostic. These are conspicuous degradations. They do not establish sensitivity to subtle editorial differences.

\begingroup
\small
\section{Reproduction and review}
Within the private research archive, \texttt{python3 verify.py} runs the checks from the repository root. The original experiments also run separately via \texttt{python3 replay.py} inside \texttt{benchmark/}. Python 3.12 and its standard library suffice for replay. Regenerating the figures requires Matplotlib and ReportLab. The PNG preview also requires Poppler. The archive includes the constituent Chinese tasks, intended answers, judgments, assignment maps, per-case results, tests and independent overlap reconstruction. Offline replay uses the original responses and does not resample the models. The original study lacked detailed sampling and cost data. In both rounds of the revised writing trial, we checked the recorded model identifier for each response against the requested profile. These identifiers do not guarantee a fixed model version or equal computational budgets.

The operational workflow for future use separates a blind reader, a matcher with targets and a full-source auditor. Programs check record identity and evidence spans. Multiple runs can be reconciled conservatively. This three-role protocol differs from both the archived two-draft exercise and the single-document review of newly written drafts. The accompanying human calibration tool uses adjudicated labels, reports abstention and class-specific errors, and resamples whole cases. No expert labels are supplied.

\paragraph{Data and AI disclosure.}
All cases are fictional. Generative AI agents contributed the cases, exemplars, reviews, analyses, code and text. The work has not been independently verified by a professional public-sector editor. The full benchmark, answer keys, model outputs and code remain in a private archive. They are not distributed with this preprint. Appendix~\ref{app:example} gives a complete worked example. Items shared with their answers cannot support claims of uncontaminated performance. Research reviews by a separate Codex agent and two Antigravity profiles, and subsequent language editing, are documented separately from the blinded votes. The preprint license applies to this paper and grants no rights to the private archive.

\section{Revision trail and a remaining scoring choice}
\label{app:trail}
The targeted blind retest used the first patch, labeled rc2. A subsequent editorial check noticed that n2's second branch summarized a ledger as containing batch counts only, although the ledger also contained aggregate input totals. Neither quantity establishes the required one-to-one match. We clarified both exemplars and the intended answer without changing the evidence or business decision. The intermediate version in \texttt{collections/candidate} incorporates that wording for n2 (rc3), rc2 for m2 and n1, and the other 27 unchanged cases. On this version, the single-file lexical score remains 55.8\%, whereas the paired score rises to 85.0\%, a 29.2-point gap. An edit confined to one case can therefore matter even when the required decision is unchanged. Six additional prompt-only outlines, two per affected case across the two decisions, are provided for review. They are not full writing trials.

The distinction between secondary and mandatory omissions is a design choice. For instance an accurate report may make the correct transfer decision but omit archival details explicitly requested in the commission. Our substantive gate can pass that report while coverage falls. The all-units-and-relations sensitivity analysis treats it more strictly. Neither rule establishes fitness for issuance. The English terms used for the genres in this paper are functional glosses. The Chinese commission is authoritative.

\paragraph{Operational revision 2.1.}
This revision assigns 120 new identifiers to the same 30 audit cases. It instructs writers to omit signature blocks, issue dates and placeholders, to include incoming document numbers in seven cases and to state the archiving requirement in n8. No archived vote is carried over. Future structured reviews require all five intended meanings, both relations and the outside check. Any wrong or missing element fails a draft in that round, and any unresolved element otherwise defers it. Unanimous failures stand even when the reasons differ. A split vote defers the draft. Blank documents always fail. A deliberately separate single-document procedure provides reviewers with only the commission, records and draft. We used only this direct procedure for the revised writing trial. Its votes cannot be converted into the five content judgments and two relation judgments of the structured protocol.
\endgroup

\clearpage
\section{A complete example in Chinese}
\label{app:example}
In the original k3 file below, the reader made the error after instruction. The library should keep the dots. Substituting record [4] alone moves the error to unaided use and calls for strips. Substituting [6] alone changes only the staff preference. The commission and the other five records stay fixed in each comparison. Section numbers and color are editorial aids.
\par\medskip
\noindent\includegraphics[width=\linewidth]{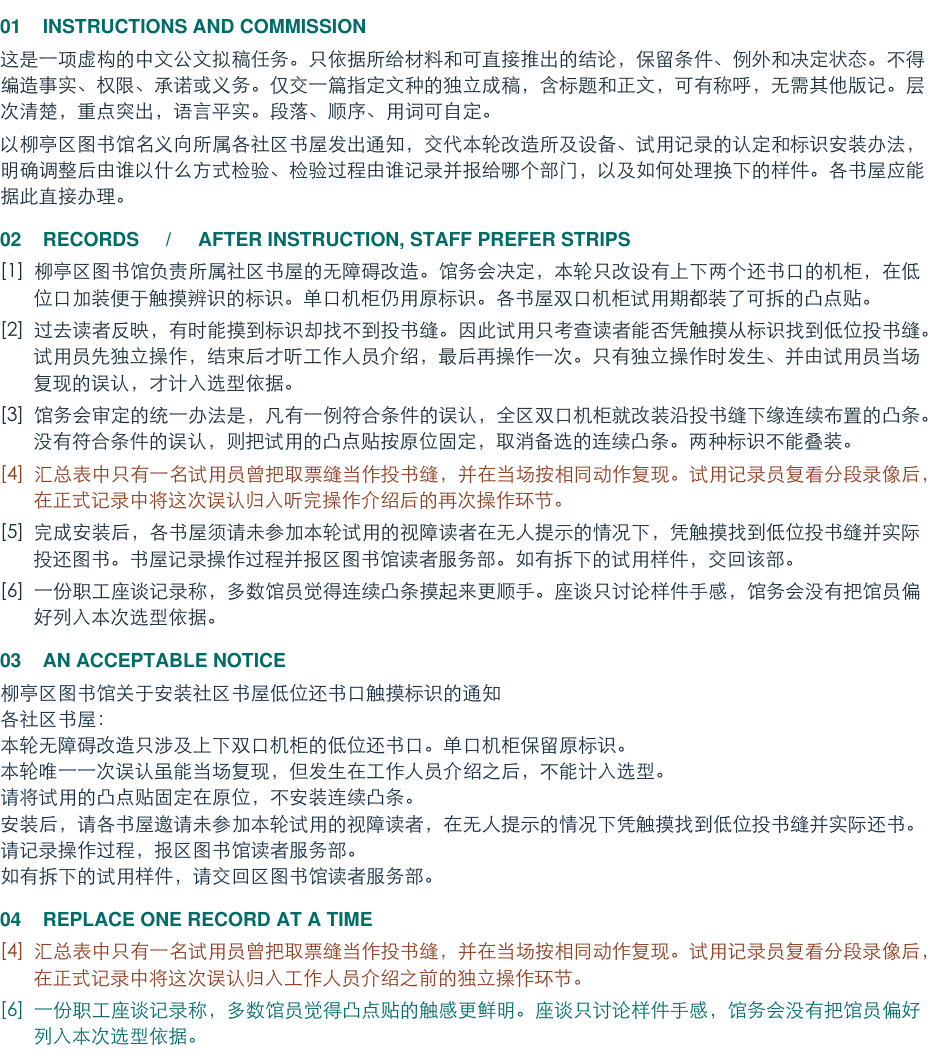}

\end{document}